\documentclass[journal]{IEEEtran}

\usepackage{amsmath,amssymb,amsfonts}
\usepackage{algorithmic}
\usepackage{graphicx}
\usepackage{textcomp}
\usepackage{xcolor}
\usepackage{booktabs}
\usepackage{multirow}
\usepackage{array}
\usepackage{cite}
\usepackage{url}

\definecolor{rankred}{RGB}{204,0,0}
\definecolor{rankgreen}{RGB}{0,128,0}
\definecolor{rankgold}{RGB}{184,134,11}
\newcommand{\rone}[1]{\textcolor{rankred}{#1}}
\newcommand{\rtwo}[1]{\textcolor{rankgreen}{#1}}
\newcommand{\rthree}[1]{\textcolor{rankgold}{#1}}

\begin{document}

\title{AU-MambaFER: Anatomically Grounded Prototypes with Mamba Temporal Modeling for Imbalanced Dynamic Facial Expression Recognition}

\author{Theophilus~Ezra~Nugroho~Pandin,~\IEEEmembership{Student~Member,~IEEE,}
        and~Yi-Zeng~Hsieh
\thanks{T. E. N. Pandin and Y.-Z. Hsieh are with the Department of Electrical Engineering, National Taiwan University of Science and Technology, Taipei 106, Taiwan (e-mail: theophilusenpandin@gmail.com; yzhsieh@mail.ntust.edu.tw). (Corresponding author: Yi-Zeng Hsieh.) This work has been submitted to the IEEE for possible publication. Copyright may be transferred without notice, after which this version may no longer be accessible.}
}

\markboth{}{}

\maketitle

\begin{abstract}
Dynamic facial expression recognition (DFER) in the wild faces two problems. Most models learn class representations from labels alone and ignore how facial muscles produce expressions. In addition, minority classes such as Disgust and Fear are rare in training data and are often missed. In this paper, we propose AU-MambaFER, a DFER framework that anchors emotion prototypes in the Action Units (AUs) of the Facial Action Coding System (FACS) and models temporal dynamics with Mamba state space models. Specifically, we build class prototypes from a FACS AU knowledge matrix. A geometry-preservation loss keeps the cosine similarity of these prototypes close to the AU Jaccard similarity of their classes. We then model the frame sequence with stacked Mamba blocks and sum the logits of a linear head and the AU anchor head. In a three-seed ablation on one DFEW fold, Mamba raises the Weighted Average Recall (WAR) in every seed but not the Unweighted Average Recall (UAR). Additionally, we reduce class imbalance at three levels: weighted sampling of the data, prototype diversity in the features, and per-class temperatures at the decision boundary. On DFEW, AU-MambaFER reaches a 5-fold mean UAR of 68.43\%, the highest among the compared visual-only methods. On FERV39K, a variant with learnable anchors instead of the AU prior reaches 46.39\%. On MAFW, the 5-fold mean UAR is 44.32\%. On DFEW, Fear recall reaches 51.66\%. The code is available at \url{https://github.com/theophiluspandin/AU-MambaFER}.
\end{abstract}


\section{Introduction}
\label{sec:intro}

\IEEEPARstart{F}{acial} expressions are one of the most direct signals in human communication, and automatic facial expression recognition (FER) supports human-computer interaction, affective computing, and social robotics. Depending on whether the input is a single image or a video, FER is divided into static FER and dynamic FER (DFER). A single image captures one moment of an expression, whereas a video also shows how the expression develops over time, which a DFER model must capture as well \cite{r2}. In-the-wild video makes this harder through head-pose changes, occlusion, uneven lighting, and ambiguous or mixed expressions.

\begin{figure}[t]
\centering
\includegraphics[width=\columnwidth]{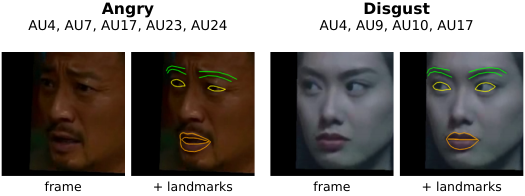}
\caption{Angry and Disgust clips from DFEW, which share AU4 and AU17.}
\label{fig:motivation}
\end{figure}

The primary challenge we address is that most DFER models treat a clip as a generic visual sequence and learn class representations from labels alone. The Facial Action Coding System (FACS) of Ekman and Friesen \cite{r1} describes every expression as a set of muscle activations called Action Units (AUs). Few DFER models use this prior, and those that do use AUs as text prompts or through an auxiliary AU loss, not as a constraint on the geometry of the class representations. Fig.~\ref{fig:motivation} shows why this matters. In each pair, a DFEW frame is shown next to its MediaPipe landmark overlay. Angry and Disgust share AU4 (brow lowerer) and AU17 (chin raiser), so their brow and chin look alike, and on DFEW 14\% of Disgust clips are classified as Angry (Fig.~\ref{fig:cm}). To tackle this, AU-MambaFER builds its class anchors from learnable AU basis vectors under a FACS prior and keeps the similarity of the class prototypes close to the AU similarity of their classes.

Another challenge we address is class imbalance. In DFER datasets, Happy, Sad, Neutral, and Angry dominate the training data, while Disgust and Fear are rare, so deep models often miss these two classes and lose UAR, which weights all classes equally. To address this issue, AU-MambaFER acts at three levels: a weighted sampler draws the minority classes more often (data), a diversity loss keeps the prototypes of a class apart (features), and a per-class learnable temperature can give a minority class a softer boundary (decision boundary).

For temporal modeling, Mamba state space models \cite{r10} offer linear-time sequence modeling with input-dependent state transitions. General-purpose Mamba vision models \cite{r30,r32} pass their output to a classifier. We instead feed the Mamba output to both a linear head and the AU anchor head, so that the same temporal features serve the label decision and the anatomical prototypes. We also study an asymmetric variant that gives the anchor head its own Transformer branch (Section~\ref{sec:asym}).

\begin{figure}[t]
\centering
\includegraphics[width=0.90\columnwidth]{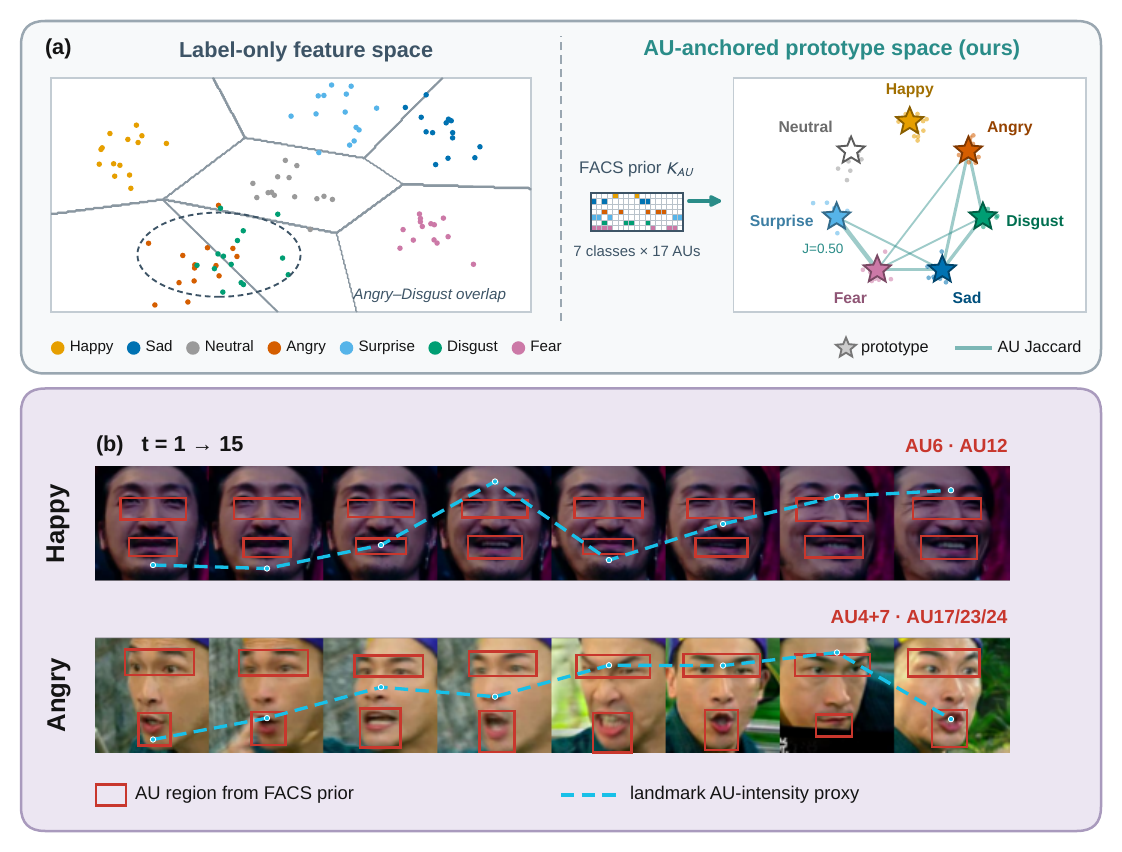}
\caption{(a) Label-only feature space versus the AU-anchored prototype space of AU-MambaFER. (b) FACS AU regions on two DFEW clips.}
\label{fig:paradigm}
\end{figure}

As shown in Fig.~\ref{fig:paradigm}(a), a model trained with labels alone can let Angry and Disgust overlap, whereas AU-MambaFER starts each class prototype from the FACS prior $K_{\text{AU}}$, so classes that share AUs lie close together (edge width: AU Jaccard similarity; schematic points). Fig.~\ref{fig:paradigm}(b) shows two DFEW clips with the AU regions of the FACS prior (red boxes) and a landmark proxy of AU intensity (dashed line). In summary, the main contributions of this work are as follows:
\begin{itemize}
\item We propose AU-MambaFER, which anchors the class prototypes of a DFER model in FACS. A learnable AU composition, initialized from an AU knowledge matrix, forms the class anchors, and a geometry-preservation loss keeps the prototype similarity close to the AU Jaccard similarity of the classes. Stacked Mamba blocks model the frame sequence and feed both heads.
\item We reduce class imbalance at three levels: weighted sampling of the data, prototype diversity in the features, and per-class learnable temperatures at the decision boundary.
\item Experiments on three in-the-wild and three lab-controlled benchmarks show that AU-MambaFER reaches a 5-fold mean UAR of 68.43\% on DFEW, the highest among the compared visual-only methods, and the highest Disgust recall among the compared methods (36.54\%).
\end{itemize}

\section{Related Work}
\label{sec:related}
In this section, we relate AU-MambaFER to four lines of previous work.

\subsection{Dynamic Facial Expression Recognition}
DFER methods can be divided into lab-controlled and in-the-wild methods based on their datasets. Lab-controlled datasets are small, and methods on them range from hand-crafted descriptors to deep networks such as the phase-space network PSRNet \cite{r4}. Large in-the-wild datasets such as DFEW \cite{r5}, FERV39K \cite{r22}, and MAFW \cite{r23} have moved the field to end-to-end deep learning. In-the-wild models learn spatiotemporal features with 3D CNNs, such as M3DFEL \cite{r7}, which treats DFER as multi-instance learning, or use Transformers for spatial modeling, temporal modeling, or both \cite{r3,r2}. Masked autoencoders pre-trained on unlabeled facial video form another family \cite{r6,r68}. Most of these methods first detect and align the face. PTH-Net \cite{rpth} removes this step: it builds a temporal feature pyramid from raw video and separates target from non-target frames with a Scalable Semantic Distinction layer.

Another line of work adapts the vision-language model CLIP \cite{rclip} to DFER, and AU-MambaFER also uses a CLIP image encoder. DFER-CLIP \cite{r58} adds Transformer encoders over the CLIP frame features and matches the clip with descriptions of facial behavior generated by a large language model (LLM) and a learnable context token. A$^{3}$lign-DFER \cite{r37} replaces the label text with a learnable multi-dimensional alignment token and aligns text and video in the affective, dynamic, and bidirectional aspects. FineCLIPER \cite{r34} describes each class from positive and negative aspects and adds face segmentation masks, landmarks, and descriptions of facial changes generated by a multimodal LLM. PE-CLIP \cite{r36} adapts CLIP with a GRU-based temporal adapter and a shared adapter and learns prompts for visual and AU-based text inputs. In all four methods, each class is represented by a text embedding. AU-MambaFER uses no text encoder: its class prototypes are built from a FACS AU knowledge matrix, and a loss keeps their geometry close to the AU similarity of the classes.

\subsection{Action Units and Anatomical Grounding}
FACS \cite{r1} gives an anatomical vocabulary of facial muscle activations, and Du et al. \cite{rdu} list the prototypical and variant AUs of basic and compound emotions. Most AU research targets AU recognition itself. Semantic-relationship graphs \cite{r19} and edge-feature relation graphs \cite{r20} model pairwise AU dependencies for static AU recognition. The ABAW challenge \cite{r21} evaluates AU detection, expression recognition, and valence-arousal estimation.

In DFER, AUs mostly enter through the inputs or the loss. AU-DFER \cite{r9} quantifies the contribution of each AU to each expression in a weight matrix and adds this prior to an existing DFER network through an AU loss, and PE-CLIP \cite{r36} uses AU-based text inputs for its CLIP prompts. In contrast, AU-MambaFER uses its AU knowledge matrix to build the class prototypes themselves: the matrix initializes the AU composition of each class, and a loss keeps the prototype geometry close to the AU Jaccard similarity during the whole training. To our knowledge, no prior DFER method constrains its prototype geometry with AU co-activation during training.

\subsection{State-Space Models for Sequence Modeling}
Structured state space models (SSMs) model a sequence through a recurrent hidden state in linear time. Mamba \cite{r10} makes the state transitions input-dependent (``selective''), so that each position can decide how much of the past to keep. Vision Mamba \cite{r30} and VMamba \cite{r31} apply selective SSMs to images, and VideoMamba \cite{r32} applies them to video understanding. These general-purpose models pass their output to a single classification head.

Selective SSMs have also been applied to DFER. GM-GReFEL \cite{rgmgrefel} scans spatiotemporal tubelets with GroupMamba and votes against learned geometric anchors to handle label noise. AU-MambaFER applies a stack of Mamba blocks to the per-frame CLIP features and feeds the output to both a linear head and the AU anchor head. We report the effect of the Mamba blocks on WAR and UAR separately (Section~\ref{sec:ablation}).

\subsection{Class Imbalance in Affective Computing}
In DFEW, FERV39K, and MAFW, Disgust and Fear are the two rarest of the seven basic classes, together 9.0\%, 11.3\%, and 13.8\% of the clips. Cost-sensitive learning re-weights the loss of each class \cite{r43}, and the class-balanced loss sets these weights from the effective number of samples \cite{r44}. Focal loss \cite{rfocal} lowers the loss of well-classified samples, so training focuses on hard ones. Data-level remedies over-sample or augment rare classes.

For DFER, MICACL \cite{r64} addresses the long-tailed class distribution with multi-instance category-aware contrastive learning. Most of these remedies act at a single level. In contrast, we treat minority-class failure as a problem of the data, the features, and the decision boundary at once. A weighted sampler draws Disgust and Fear five times more often, a diversity loss keeps the prototypes of a class apart, and a per-class learnable temperature can give a minority class a softer boundary (Section~\ref{sec:losses}).

\section{Methodology}
\label{sec:method}

\textit{DFER definition:} We first define the DFER task formally. Specifically, given a video clip $V$ with $N$ frames, DFER maps $V$ to an emotion label $y \in \{1,\dots,C\}$. We also use a fixed AU knowledge matrix $K_{\text{AU}} \in \{0,1\}^{C\times17}$ that encodes the AUs of each class. $C$ is 7 on DFEW and FERV39K, 11 on MAFW, and 6 or 8 on the lab datasets; Neutral and Calm have an all-zero row.

\textit{Rephrasing the issue:} In-the-wild DFER presents two main challenges: (1) the class representations should follow the anatomy in $K_{\text{AU}}$ and not only the labels, and (2) rare classes need help at several levels. For (1), we constrain the learned prototypes to stay geometrically consistent with $K_{\text{AU}}$ during training (Sections~\ref{sec:method}-E to~\ref{sec:method}-G). For (2), we act in the sampler, the prototype regularizer, and the per-class temperatures (Section~\ref{sec:losses}).

\subsection{Architecture Overview}
\begin{figure*}[t]
\centering
\includegraphics[width=\textwidth]{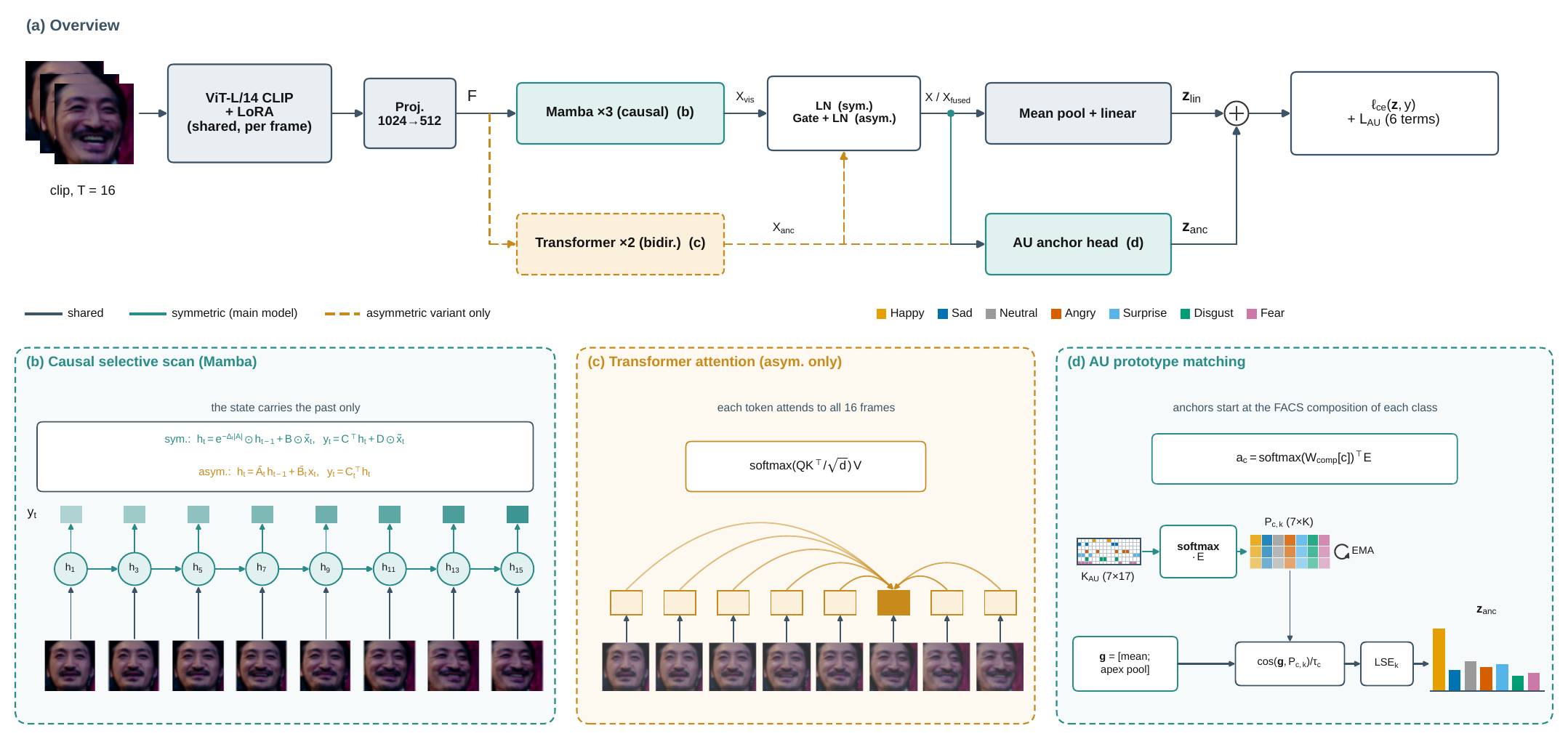}
\caption{Overall architecture of AU-MambaFER and its asymmetric variant. (a) Overview. (b) Causal selective scan of the Mamba blocks. (c) Bidirectional attention of the Transformer branch. (d) AU prototype matching.}
\label{fig:architecture}
\end{figure*}

As shown in Fig.~\ref{fig:architecture}(a), the overall architecture of AU-MambaFER consists of three main parts. Initially, a ViT-L/14 CLIP backbone with Low-Rank Adaptation (LoRA) encodes each frame, and a projection maps the features to a common dimension (Sections~\ref{sec:method}-B and~\ref{sec:method}-C). Next, a stack of three causal Mamba blocks models the frame sequence (Fig.~\ref{fig:architecture}(b); Section~\ref{sec:method}-D). Finally, a linear head and an AU anchor head produce two sets of logits that are summed. The anchor head matches the clip to multi-phase prototypes built from the FACS knowledge matrix (Fig.~\ref{fig:architecture}(d); Sections~\ref{sec:method}-E to~\ref{sec:method}-H).

In Fig.~\ref{fig:architecture}, slate lines are shared by both variants, teal lines belong to the symmetric main model, and dashed amber parts belong only to the asymmetric variant of Section~\ref{sec:asym}, in which a Transformer branch feeds the anchor head and a gate fuses it with the Mamba output (Eqs.~(\ref{eq:gate})--(\ref{eq:fuse})). Panels (b)--(d) show the causal scan of each variant, the bidirectional attention of the Transformer branch, and the matching of the clip descriptor with the AU prototypes, whose colors denote the emotion classes.

A batch holds $B$ clips of $T=16$ frames, $C=3$ channels, and $H=W=224$ pixels. The network outputs
\begin{equation}
z = z_{\text{linear}} + z_{\text{anchor}},
\label{eq:dualhead}
\end{equation}
the element-wise sum of a linear head and an AU anchor head. The linear head learns discriminative features, and the anchor head learns the FACS-grounded metric.

\subsection{Frame Sampling}
Clips differ in length, while a mini-batch needs the same number of frames per clip. To address this, we sample $T=16$ frames uniformly from a clip $V$ with $N$ frames,
\begin{equation}
i_k = \left\lfloor k \cdot \frac{N-1}{T-1} \right\rfloor, \quad k = 0,\dots,T-1,
\label{eq:sampling}
\end{equation}
where $i_k$ is the index of the $k$-th selected frame. The first and the last frame are always selected, so the 16 frames span the whole clip at a nearly constant stride and keep the temporal order that the causal scan of Section~\ref{sec:method}-D relies on. Clips shorter than $T$ frames keep all their frames and are padded by repeating the last frame. The same indices are used in training and testing, and each selected frame is converted to RGB and resized to $224\times224$ pixels.

\subsection{Backbone: ViT-L/14 CLIP with LoRA}
As shown in Fig.~\ref{fig:architecture}(a), we employ ViT-L/14 CLIP \cite{rclip}, pre-trained on 400M image-text pairs, as the backbone. It has 24 transformer layers, 16 attention heads, hidden dimension 1024, and about 303M parameters. Each frame is split into $16\times16=256$ patches of $14\times14$ pixels, which gives 257 tokens (256 patches and one [CLS] token). Full fine-tuning of 307M parameters is too costly for DFER-scale data. We therefore add LoRA \cite{r41} to the QKV projections and both MLP layers of every block. For a frozen weight $W_0$,
\begin{equation}
h = W_0 x + \frac{\alpha}{r} B A x,
\label{eq:lora}
\end{equation}
where $A \in \mathbb{R}^{r\times d}$ is Kaiming-initialized and $B \in \mathbb{R}^{d\times r}$ is zero-initialized, so training starts at the pre-trained weights. We use rank $r=16$ and scaling $\alpha=32$. Only $A$ and $B$ are trained. LoRA adds 6.3M trainable parameters, 2.1\% of the backbone, which limits overfitting.

We take the final-layer [CLS] token of each frame and project it to $d=512$:
\begin{equation}
f_k = \mathrm{Dropout}\big(\mathrm{GELU}(\mathrm{LN}(W_p c_k + b_p))\big),
\label{eq:proj}
\end{equation}
where $c_k \in \mathbb{R}^{1024}$ is the [CLS] token of frame $k$. This gives the frame-feature sequence $F \in \mathbb{R}^{B \times T \times 512}$.

\subsection{Temporal Modeling: Stacked Mamba Blocks}
The per-frame features $F$ carry no temporal context, so we stack $L=3$ pre-normalization Mamba blocks:
\begin{equation}
X^{(l)} = X^{(l-1)} + \mathrm{Dropout}\big(\mathrm{Mamba}(\mathrm{LN}(X^{(l-1)}))\big),
\label{eq:mambablock}
\end{equation}
for $l=1,\dots,L$. Each block uses expansion factor 2 and state dimension $d_{\text{state}}=16$, so the inner width is $d_{\text{in}}=1024$. Inside the block, a selective SSM splits the input projection into a content path $\tilde{x}_t$ and a gate path $z_t$, and makes the step size depend on the input:
\begin{align}
\tilde{x}_t &= \tanh(W_x x_t), \quad z_t = W_z x_t, \label{eq:bc}\\
\Delta_t &= 0.1\,\sigma(W_\Delta \tilde{x}_t + b_\Delta), \label{eq:delta}\\
h_t &= \exp(-\Delta_t \odot |A|) \odot h_{t-1} + B \odot \tilde{x}_t, \label{eq:state}\\
y_t &= W_o\big[(C^{\top} h_t + D \odot \tilde{x}_t) \odot \tanh(z_t)\big], \label{eq:output}
\end{align}
where $A, B, C \in \mathbb{R}^{d_{\text{in}} \times d_{\text{state}}}$ and $D \in \mathbb{R}^{d_{\text{in}}}$ are learned and shared over time, $A$ starts at $-1$, and $\tilde{x}_t$ and $\Delta_t$ are broadcast over the state dimension. The factor $\exp(-\Delta_t \odot |A|)$ lies in $(0,1)$ because $\Delta_t>0$, so the state decays stably. The input-dependent step $\Delta_t$ sets how much of the past each position keeps or forgets. It is the selective part of the scan, since $B$ and $C$ do not depend on the input. The block has no convolution and runs without the CUDA kernel of Mamba \cite{r10}. Combining Eq.~(\ref{eq:state}) and Fig.~\ref{fig:architecture}(b), the state $h_t$ depends only on frames $1,\dots,t$, so the Mamba stack reads the clip in temporal order.

\begin{figure}[t]
\centering
\includegraphics[width=0.92\columnwidth]{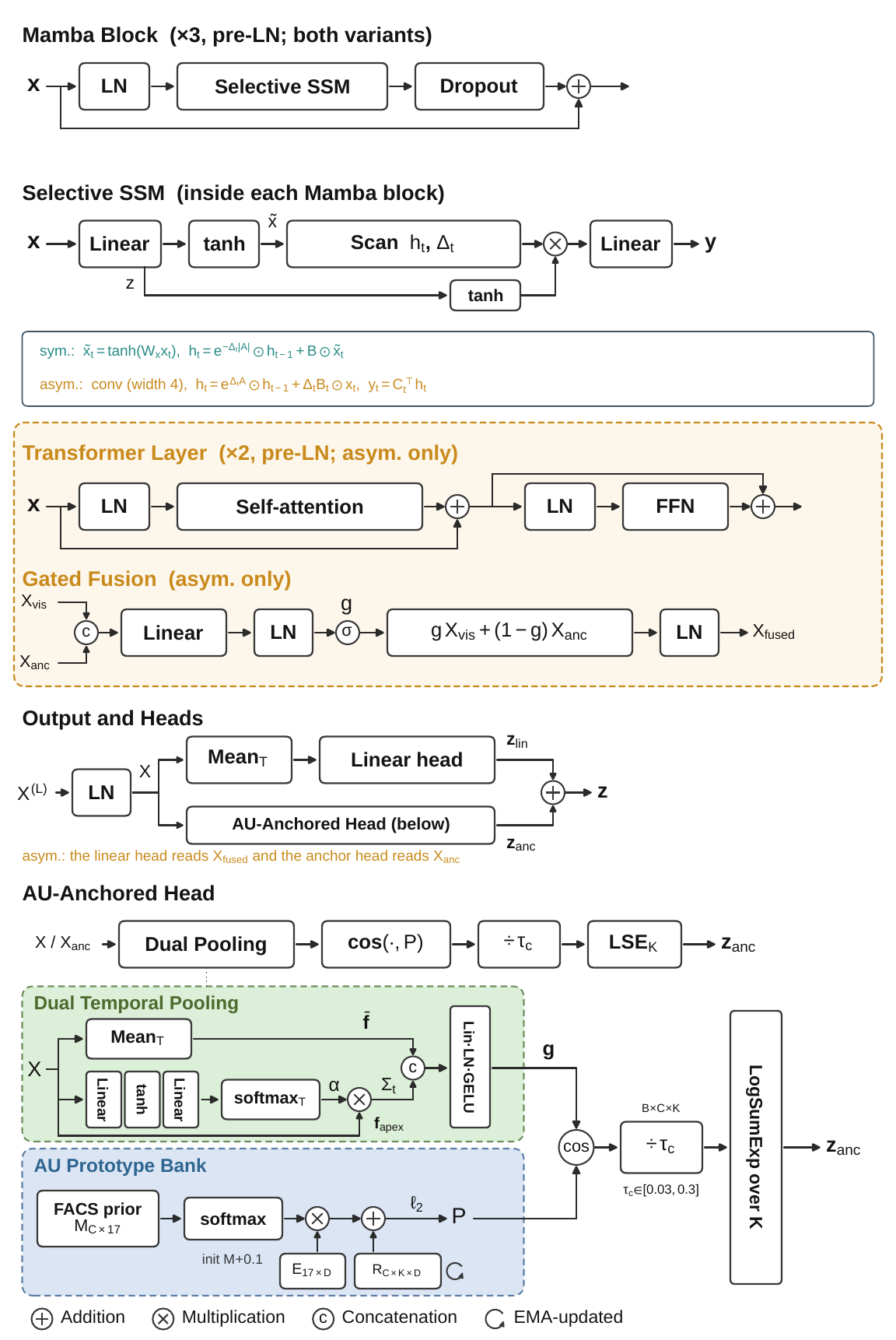}
\caption{Layer details of AU-MambaFER and its asymmetric variant (amber: asymmetric variant only).}
\label{fig:layers}
\end{figure}

The output of the last block is normalized, $X = \mathrm{LN}(X^{(L)})$, and feeds both heads: the linear head after mean pooling, and the AU anchor head as a full sequence. Fig.~\ref{fig:layers} details each layer: the Mamba block and its selective SSM with the scan of each variant (teal: main model; amber: asymmetric variant), the Transformer layer and gated fusion of the asymmetric variant, the two heads, and the AU anchor head with its dual temporal pooling and prototype bank.

\subsection{FACS AU Knowledge Matrix and AU Composition}
As shown in Table~\ref{tab:aumatrix}, a fixed binary matrix $K_{\text{AU}} \in \{0,1\}^{7 \times 17}$ marks the active AUs of each DFEW class, following the prototypical and variant AUs reported by Du et al. \cite{rdu} (e.g., AU4 in Disgust is a variant used by 31\% of their subjects), except that AU25 is not used for Happy and Surprise and AU27 is added to Surprise. MAFW adds four rows for Contempt, Anxiety, Helplessness, and Disappointment (e.g., Contempt: AU23+AU24). The AU prior $K_{\text{AU}}$ is not a hard selector; it initializes a learnable composition matrix,
\begin{equation}
W_{\text{comp}}^{(0)} = K_{\text{AU}} + 0.1,
\label{eq:comp_init}
\end{equation}
so every AU starts with a small positive weight. After the softmax of Eq.~(\ref{eq:softmax}), an active AU starts with $e \approx 2.7$ times the weight of an inactive one. A row-wise softmax turns each row into a distribution over AUs,
\begin{equation}
\alpha_c = \mathrm{softmax}(W_{\text{comp}}[c,:]).
\label{eq:softmax}
\end{equation}
This distribution weights $A=17$ learnable AU basis vectors $E \in \mathbb{R}^{17\times512}$ (Xavier-initialized) to form the base anchor of class $c$:
\begin{equation}
a_c = \alpha_c^{\top} E.
\label{eq:baseanchor}
\end{equation}
Classes that share AUs start with close anchors, because $\alpha_c$ is a convex combination. For example, Fear and Surprise share AU1/AU2. Fig.~\ref{fig:architecture}(d) shows this path from $K_{\text{AU}}$ to the prototypes.

\begin{table}[t]
\centering
\caption{FACS AU Knowledge Matrix of the Seven DFEW Classes (1: Active AU)}
\label{tab:aumatrix}
\resizebox{\columnwidth}{!}{%
\begin{tabular}{lccccccc}
\toprule
AU & Happy & Sad & Neutral & Angry & Surprise & Disgust & Fear \\
\midrule
AU1  & 0 & 1 & 0 & 0 & 1 & 0 & 1 \\
AU2  & 0 & 0 & 0 & 0 & 1 & 0 & 1 \\
AU4  & 0 & 1 & 0 & 1 & 0 & 1 & 1 \\
AU5  & 0 & 0 & 0 & 0 & 1 & 0 & 1 \\
AU6  & 1 & 0 & 0 & 0 & 0 & 0 & 0 \\
AU7  & 0 & 0 & 0 & 1 & 0 & 0 & 0 \\
AU9  & 0 & 0 & 0 & 0 & 0 & 1 & 0 \\
AU10 & 0 & 0 & 0 & 0 & 0 & 1 & 0 \\
AU12 & 1 & 0 & 0 & 0 & 0 & 0 & 0 \\
AU15 & 0 & 1 & 0 & 0 & 0 & 0 & 0 \\
AU17 & 0 & 1 & 0 & 1 & 0 & 1 & 0 \\
AU20 & 0 & 0 & 0 & 0 & 0 & 0 & 1 \\
AU23 & 0 & 0 & 0 & 1 & 0 & 0 & 0 \\
AU24 & 0 & 0 & 0 & 1 & 0 & 0 & 0 \\
AU25 & 0 & 0 & 0 & 0 & 0 & 0 & 1 \\
AU26 & 0 & 0 & 0 & 0 & 1 & 0 & 1 \\
AU27 & 0 & 0 & 0 & 0 & 1 & 0 & 0 \\
\bottomrule
\end{tabular}}
\end{table}

\subsection{Multi-Phase Prototype Token Bank}
Following prototype-based metric learning \cite{r33}, we represent each class $c$ by $K$ prototypes instead of one centroid. They correspond to the onset ($k=0$), mid ($k=1$), and apex ($k=2$) phases. FACS \cite{r1} and Valstar and Pantic \cite{rvalstar} describe a facial action as onset, apex, and offset. We merge the offset into the apex-adjacent phase, because our $K \le 5$ prototypes summarize coarse chunks rather than single frames. $K$ is therefore the number of temporal chunks in the EMA update, not a claim that an expression has exactly $K$ physiological stages. The $k$-th prototype adds a small learnable residual to the base anchor:
\begin{equation}
p_{c,k} = \frac{a_c + r_{c,k}}{\lVert a_c + r_{c,k} \rVert_2},
\label{eq:prototype}
\end{equation}
where $r_{c,k}$ starts as small Gaussian noise ($\sigma=0.01$). All $K$ prototypes of a class therefore start near its AU anchor. The bank $P \in \mathbb{R}^{7\times K\times512}$ holds all unit-norm prototypes.

We pre-compute a pairwise AU Jaccard similarity from $K_{\text{AU}}$. With $k_i \equiv K_{\text{AU}}[c_i,:]$ the AU row of class $c_i$,
\begin{equation}
J[c_1,c_2] = \frac{k_1 \cdot k_2}{\lVert k_1 \rVert_1 + \lVert k_2 \rVert_1 - k_1 \cdot k_2 + \epsilon}.
\label{eq:jaccard}
\end{equation}
Here, $J$ is the target of the geometry-preservation loss (Section~\ref{sec:losses}), which keeps the prototype cosine similarity close to the FACS similarity.

\subsection{Phase-Aware EMA Prototype Updates}
\begin{figure*}[t]
\centering
\includegraphics[width=0.86\textwidth]{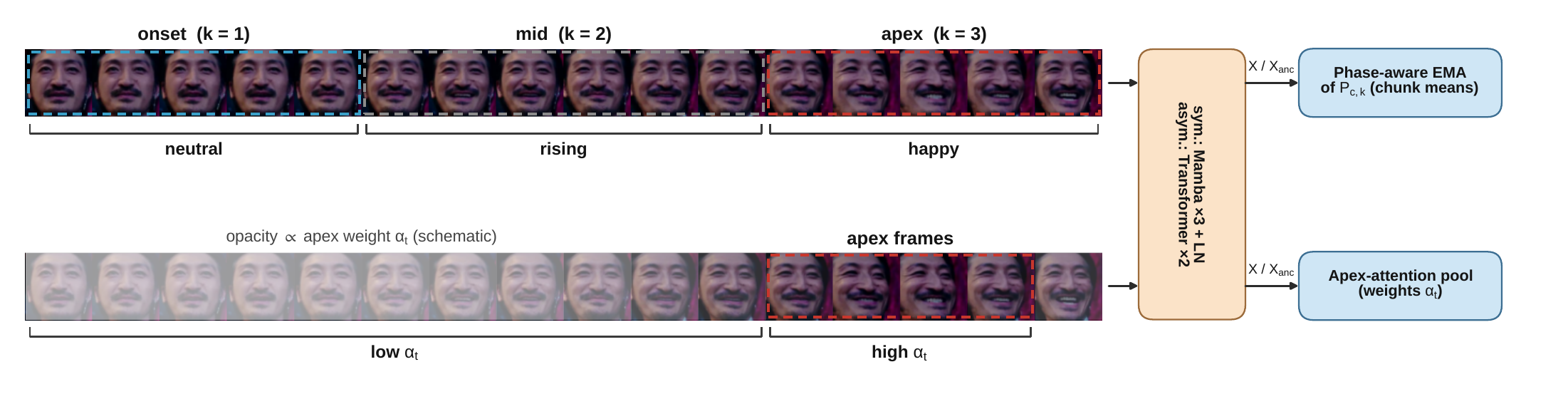}
\caption{Phase-aware processing of a DFEW Happy clip ($K=3$). Top: the onset, mid, and apex chunks that drive the EMA update. Bottom: frame opacity shows the apex weight $\alpha_t$ of the pooling (schematic).}
\label{fig:phase}
\end{figure*}

For each class $c$ in a batch, we split the time axis into $K$ equal chunks, one per phase. An EMA buffer per class and phase follows the mean feature of its chunk:
\begin{equation}
\mu_{c,k} \leftarrow (1-m)\, \mu_{c,k} + m \cdot \mathrm{Normalize}\big(\bar{X}_{c,k}\big),
\label{eq:ema}
\end{equation}
with momentum $m=0.05$, computed without gradients. A soft nudge with coefficient 0.10 then moves the residual $r_{c,k}$ toward the EMA target, scaled to the same magnitude. This stabilizes the prototypes of minority classes, which receive few gradient updates. Fig.~\ref{fig:phase} illustrates this on a DFEW Happy clip with $K=3$: the onset, mid, and apex chunks (top) drive the EMA update, and frame opacity (bottom) shows the apex weight $\alpha_t$ of the pooling in Section~\ref{sec:losses} (schematic). Both use the features that enter the anchor head, $X$ in the main model and $X_{\text{anc}}$ in the asymmetric variant.

\begin{figure*}[t]
\centering
\includegraphics[width=0.60\textwidth]{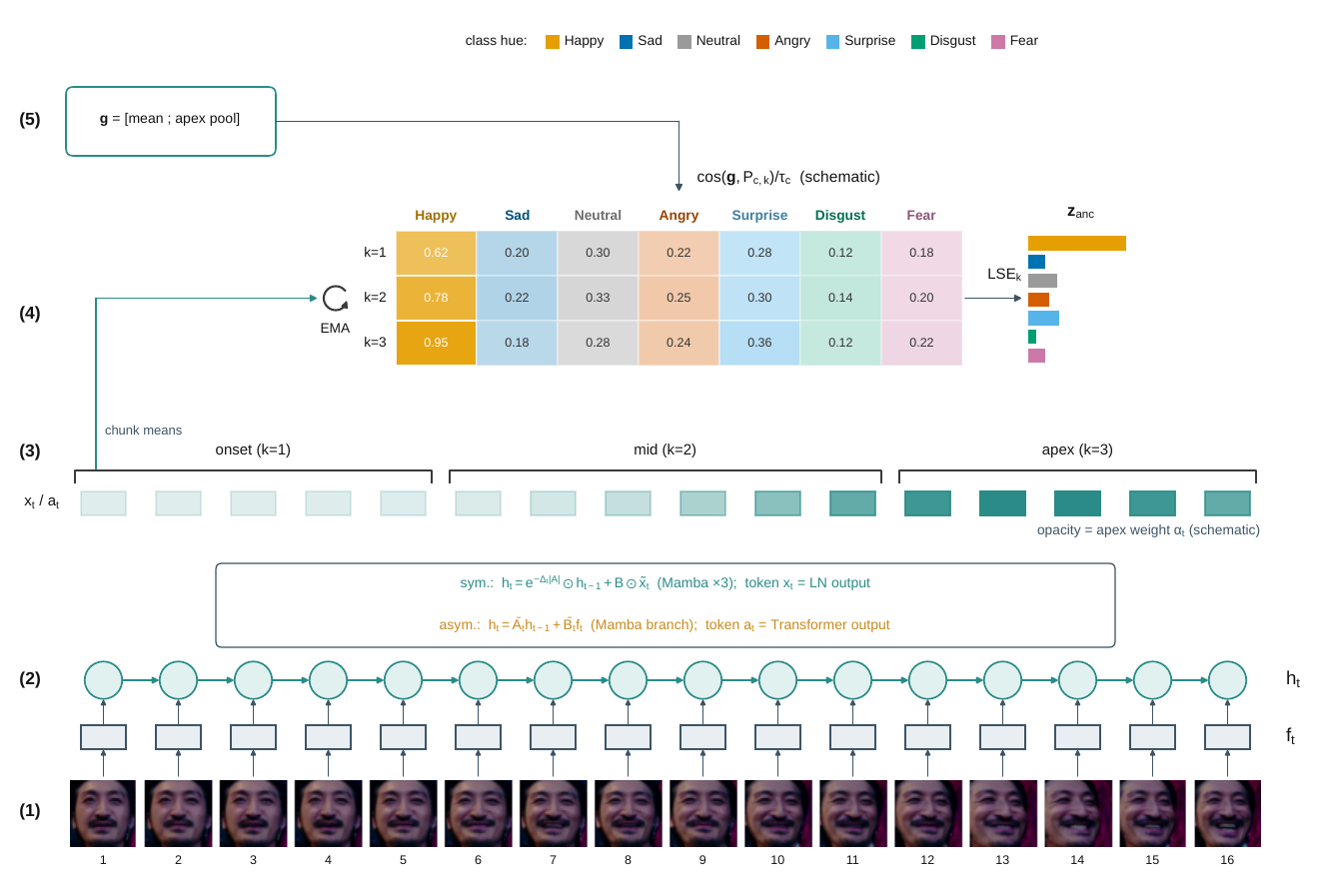}
\caption{Token-level data flow of the AU anchor head (schematic values).}
\label{fig:dataflow}
\end{figure*}

\subsection{Prediction and Loss Functions}
\label{sec:losses}
After the Mamba blocks, the anchor head uses dual temporal pooling. A plain mean of $X$ over the $T$ frames is concatenated with an apex-weighted pool, in which a small MLP scores each frame and a softmax turns the scores into weights. The concatenation is projected back to $d=512$. The anchor logits use a $\log\sum\exp$ over the $K$ prototypes of each class, scaled by a per-class learnable temperature $\tau_c \in [0.03, 0.30]$. This temperature is the decision-boundary level of our imbalance strategy: a minority class can learn a larger $\tau_c$ and a softer boundary. The anchor logits are added to the linear logits as in Eq.~(\ref{eq:dualhead}). Fig.~\ref{fig:dataflow} follows one clip through the anchor head with schematic values: the frame features (1) pass the causal scan (2), the resulting tokens are split into phase chunks (3), the chunk means update the prototypes $P_{c,k}$ by EMA, and the cosine scores of the clip descriptor $\mathbf{g}$ (5) are aggregated by LogSumExp into the anchor logits (4).

During training, the main loss on the combined logits is focal loss \cite{rfocal} with $\gamma=2$. Its class weights follow the effective number of samples \cite{r44}, with an extra $1.5\times$ weight on Disgust and Fear. On FERV39K, the main loss is plain cross-entropy. The anchor head also has six auxiliary losses:
\begin{itemize}
\item an alignment loss that pulls each sample toward its closest same-class prototype;
\item a temporal-smoothness loss on frame-to-frame cosine similarity;
\item the AU geometry-preservation loss between prototype cosine similarity and $J$;
\item an AU-prior loss, the KL divergence between the softmax of $W_{\text{comp}}$ and the AU prior, for classes with at least one active AU;
\item an apex-entropy loss that makes the apex weights peak;
\item a diversity loss that keeps the $K$ prototypes of a class apart (feature level).
\end{itemize}
The weights of the six auxiliary losses are 1.5, 0.5, 0.5, 0.3, 0.2, and 0.1, in the order listed.
A weighted random sampler rebalances the training data by drawing the minority classes five times more often (data level). Together, these form the three-level imbalance strategy for Disgust and Fear.

\subsection{Asymmetric Variant}
\label{sec:asym}
We further design an asymmetric variant of AU-MambaFER that gives the AU anchor head its own temporal context. Specifically, the frame features $F$ pass through two parallel streams. The visual stream is the Mamba stack and outputs $X_{\text{vis}}$, and the anchor stream is a 2-layer Pre-LN Transformer encoder (8 heads, feed-forward dimension 2048) that outputs $X_{\text{anc}}$. A learned per-element gate then fuses the two streams:
\begin{align}
g &= \sigma\big(\mathrm{LN}(W_g[X_{\text{vis}}; X_{\text{anc}}] + b_g)\big), \label{eq:gate}\\
X_{\text{fused}} &= \mathrm{LN}\big(g \odot X_{\text{vis}} + (1-g) \odot X_{\text{anc}}\big), \label{eq:fuse}
\end{align}
where $\sigma$ is the sigmoid function, $\mathrm{LN}$ is layer normalization, $[\cdot\,;\cdot]$ denotes concatenation, and $\odot$ is the element-wise product. The fused sequence feeds the linear head after mean pooling, while $X_{\text{anc}}$ feeds the AU anchor head, so that the two heads read different features.

Additionally, the Mamba blocks of this variant adopt the full selective scan of Mamba \cite{r10}, in which $B_t$, $C_t$, and the step size $\Delta_t$ depend on the input:
\begin{align}
B_t &= \mathrm{Linear}_B(x_t), \label{eq:s6a}\\
C_t &= \mathrm{Linear}_C(x_t), \label{eq:s6c}\\
\Delta_t &= \mathrm{softplus}\big(\mathrm{Linear}_\Delta(x_t)\big), \label{eq:s6dt}\\
h_t &= \exp(\Delta_t A) \odot h_{t-1} + \Delta_t B_t \odot x_t, \label{eq:s6b}\\
y_t &= C_t^{\top} h_t, \label{eq:s6y}
\end{align}
where $x_t$ and $h_t$ are the input and the hidden state at frame $t$, and $A$ is the learnable state matrix. A depthwise convolution of width 4 precedes the scan, and the frame projection uses batch normalization instead of layer normalization. Figs.~\ref{fig:architecture} and~\ref{fig:layers} show the variant next to the main model (dashed amber parts). The main results use the symmetric model, and the comparison of the two variants is given in Supplementary Section~S4.

\section{Experiments}
\label{sec:exp}

\subsection{Datasets and Protocol}
We conduct experiments on three in-the-wild benchmarks. DFEW \cite{r5} has 16,372 clips from over 1,500 films. We use the 11,697 clips with a single label among seven basic emotions, listed in the official 5-fold cross-validation split. FERV39K \cite{r22} has 38,935 clips from four scenarios (Daily Life, Talk Show, Official Event, Weak Interactive) and uses the official 31,088/7,847 train/test split. MAFW \cite{r23} has 10,045 clips. We use the 9,172 single-labeled clips of its 11 classes, which add Contempt, Anxiety, Helplessness, and Disappointment to the seven basic classes, evaluated with the official 5-fold cross-validation. On these three benchmarks, following common practice, we evaluate each run on the test fold after every epoch and report the epoch with the highest UAR; the same metrics drive early stopping, so these numbers are optimistic. With validation-based selection (Supplementary Section~S3), the UAR is 68.36/67.23 on DFEW, 42.48/43.87 on MAFW, and 45.11/45.16 on FERV39K (seeds 42/43; asymmetric $K=3$ variant on DFEW and MAFW, AU-prior model with flip test-time augmentation on FERV39K).

We also use three lab-controlled, acted datasets to test transfer beyond in-the-wild video. Each has subject-independent folds and a validation subset from the training subjects. CREMA-D \cite{r52} has 7,441 clips from 91 actors, six emotions, and 5 folds. RAVDESS \cite{r53} has 1,440 video-only speech clips from 24 actors, eight emotions including Calm, and 6 folds. eNTERFACE05 \cite{renterface} has 1,287 clips, six emotions without Neutral, and 5 folds. On these datasets, we select the checkpoint by validation UAR and evaluate each test fold once (Section~\ref{sec:lab}; per-fold results in Supplementary Table~S1). Fig.~\ref{fig:gallery} shows sample apex frames from the in-the-wild datasets. They vary in lighting, head pose, occlusion, and image quality.

\begin{figure}[t]
\centering
\includegraphics[width=0.85\columnwidth]{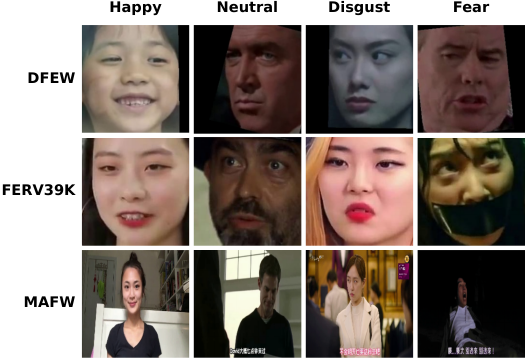}
\caption{Sample apex frames from DFEW, FERV39K, and MAFW for four shared emotions.}
\label{fig:gallery}
\end{figure}

We evaluate AU-MambaFER with two metrics. Unweighted Average Recall (UAR) is the main one, because it weights all classes equally, and Weighted Average Recall (WAR, the overall accuracy) is the second. Like the CLIP-based DFER methods \cite{r58,r37,r34,r36}, we use a CLIP image encoder \cite{rclip}, here ViT-L/14. All experiments use it with LoRA (rank $r=16$ by default) and run on one NVIDIA RTX 5090 GPU. We train with AdamW (weight decay 0.05), a peak learning rate of $1\times10^{-4}$, a 5-epoch linear warmup followed by cosine decay, $T=16$ frames, and EMA decay 0.9995. Training stops when UAR, WAR, and the minority-class recall have not improved for 15 epochs. The main loss is focal loss on DFEW, MAFW, and the lab-controlled datasets and cross-entropy on FERV39K (Section~\ref{sec:losses}). The batch size is 8 on the in-the-wild datasets and 4 on the lab-controlled datasets, and the number of epochs trained in each fold is listed in Supplementary Section~S5.

As shown in Table~\ref{tab:fervimbalance}, the FERV39K training split is imbalanced: Neutral covers 25.1\% of the samples, while Fear covers 5.4\% and Disgust 5.9\%, a 4--5$\times$ gap. DFEW and MAFW show the same pattern \cite{r5,r23}. This gap motivates the three-level imbalance strategy of Section~\ref{sec:losses}.

\begin{table}[t]
\centering
\caption{Training-Sample Distribution of FERV39K}
\label{tab:fervimbalance}
\begin{tabular}{lcc}
\toprule
Emotion & Samples & Share (\%) \\
\midrule
Happy & 5,854 & 18.8 \\
Sad & 5,523 & 17.8 \\
Neutral & 7,790 & 25.1 \\
Angry & 5,906 & 19.0 \\
Surprise & 2,502 & 8.1 \\
Disgust & 1,833 & 5.9 \\
Fear & 1,680 & 5.4 \\
\midrule
Total & 31,088 & 100.0 \\
\bottomrule
\end{tabular}
\end{table}

\subsection{Comparison with State-of-the-Art Methods}
In this subsection, we compare AU-MambaFER with published methods on DFEW, FERV39K, and MAFW. For each method, we take the best result in its main comparison table.

\subsubsection{Results on DFEW}
As shown in Table~\ref{tab:dfew}, which lists 19 published methods, AU-MambaFER with $K=1$ reaches a mean UAR of 68.43\% over five folds, the highest among the visual-only methods and 1.63 points above S4D (66.80\%). Only the audio-visual CLAIP-Emo with a ViT-L/14 backbone reports a higher UAR (69.52\%) and WAR (80.14\%). AU-MambaFER also has the highest Disgust recall (36.54\%) and Fear recall (51.66\%) among the methods that report per-class results, ahead of MICACL (29.65\%) and PTH-Net (47.73\%), respectively. Table~\ref{tab:minority} compares minority-class recall with three baselines. AU-MambaFER has the highest Disgust and Fear recall of the four. This indicates that the UAR gain comes mainly from the two minority classes; on several majority classes, other methods score higher.

\begin{table}[t]
\centering
\caption{Minority-Class Recall on DFEW. Red: Best; Green: Second; Gold: Third}
\label{tab:minority}
\resizebox{\columnwidth}{!}{%
\begin{tabular}{lcccc}
\toprule
Method & Dis. (\%) & Fea. (\%) & UAR (\%) & WAR (\%) \\
\midrule
IAL \cite{r2} & 0.00 & 26.44 & 55.71 & 69.24 \\
S4D \cite{r63} & \rtwo{27.59} & \rtwo{44.57} & \rtwo{66.80} & \rone{76.68} \\
FineCLIPER \cite{r34} & \rthree{20.47} & \rthree{38.72} & \rthree{65.98} & \rthree{76.21} \\
AU-MambaFER (K=1) & \rone{36.54} & \rone{51.66} & \rone{68.43} & \rtwo{76.43} \\
\bottomrule
\end{tabular}}
\end{table}

\begin{table*}[t]
\centering
\caption{Comparison with State-of-the-Art Methods on DFEW. $^{\ast}$: Audio-Visual Method; N/A: Not Reported. Red: Best; Green: Second; Gold: Third; Best-Fold Rows Are Not Ranked}
\label{tab:dfew}
\resizebox{\textwidth}{!}{%
\begin{tabular}{lccccccccc}
\toprule
Method & Hap. & Sad. & Neu. & Ang. & Sur. & Dis. & Fea. & UAR & WAR \\
\midrule
OUS \cite{r56} & 92.40 & 75.23 & \rthree{76.03} & 74.33 & 65.98 & 0.00 & 44.12 & 60.94 & 74.10 \\
IAL \cite{r2} & 87.95 & 67.21 & 70.10 & 76.06 & 62.22 & 0.00 & 26.44 & 55.71 & 69.24 \\
LOGO-Former \cite{r57} & 85.39 & 66.52 & 68.94 & 71.33 & 54.59 & 0.00 & 32.71 & 54.21 & 66.98 \\
MAE-DFER \cite{r6} & 92.92 & 77.46 & 74.56 & 76.94 & 60.99 & 18.62 & 42.35 & 63.41 & 74.43 \\
DFER-CLIP \cite{r58} & N/A & N/A & N/A & N/A & N/A & N/A & N/A & 59.61 & 71.25 \\
A3lign-DFER \cite{r37} & N/A & N/A & N/A & N/A & N/A & N/A & N/A & 64.09 & 74.20 \\
Emotion-LLaMA$^{\ast}$ \cite{r59} & 93.05 & 79.42 & 72.47 & \rtwo{84.14} & \rtwo{72.79} & 3.45 & 44.20 & 64.21 & 77.06 \\
FineCLIPER \cite{r34} & \rthree{93.95} & \rone{83.92} & \rtwo{76.24} & \rone{84.23} & 64.35 & 20.47 & 38.72 & 65.98 & 76.21 \\
UMBEnet \cite{r60} & N/A & N/A & N/A & N/A & N/A & N/A & N/A & 64.55 & 73.93 \\
MMA-DFER$^{\ast}$ \cite{r61} & N/A & N/A & N/A & N/A & N/A & N/A & N/A & \rthree{67.01} & \rtwo{77.51} \\
CLAIP-Emo$^{\ast}$ \cite{r62} & N/A & N/A & N/A & N/A & N/A & N/A & N/A & \rone{69.52} & \rone{80.14} \\
S4D \cite{r63} & \rone{94.76} & 79.04 & 74.60 & \rthree{79.80} & \rthree{67.26} & \rthree{27.59} & 44.57 & 66.80 & 76.68 \\
MICACL \cite{r64} & 89.22 & 69.48 & 63.72 & 73.47 & 60.92 & \rtwo{29.65} & 42.57 & 63.21 & 69.56 \\
HDF \cite{r65} & 89.67 & 71.20 & 67.42 & 73.03 & 64.44 & 12.41 & 41.63 & 60.40 & 71.60 \\
PE-CLIP \cite{r36} & 91.00 & \rthree{79.62} & 71.94 & \rthree{79.80} & \rone{85.10} & 15.17 & \rthree{45.12} & 62.82 & 74.04 \\
PTH-Net \cite{rpth} & 87.89 & 71.07 & 65.46 & 75.33 & 63.99 & 24.14 & \rtwo{47.73} & 62.28 & 70.85 \\
MIDAS \cite{r66} & 92.88 & 75.18 & \rone{76.85} & 78.03 & 62.81 & 20.00 & 40.02 & 63.68 & 74.84 \\
Robust-DFER \cite{r67} & 89.69 & 69.22 & 70.18 & 71.47 & 62.08 & 0.69 & 28.71 & 56.93 & 69.73 \\
AVF-MAE++$^{\ast}$ \cite{r68} & N/A & N/A & N/A & N/A & N/A & N/A & N/A & 66.88 & \rthree{77.45} \\
\midrule
AU-MambaFER (K=1), mean (5-fold) & \rtwo{94.44} & \rtwo{81.64} & 71.74 & 78.14 & 64.88 & \rone{36.54} & \rone{51.66} & \rtwo{68.43} & 76.43 \\
AU-MambaFER (K=1), best fold & 96.30 & 86.30 & 72.30 & 79.30 & 67.00 & 34.50 & 49.70 & 69.34 & 78.00 \\
\bottomrule
\end{tabular}}
\end{table*}

\subsubsection{Results on FERV39K}
As shown in Table~\ref{tab:ferv}, AU-MambaFER with one learnable anchor per class instead of the AU prior (Mamba blocks and anchor head kept) reaches 46.39\% UAR and 55.69\% WAR on FERV39K, the highest of the listed methods. The next best is FineCLIPER (45.22\% UAR, 53.98\% WAR). Its Disgust recall (20.80\%) is the highest among methods that report per-class results.

\begin{table}[t]
\centering
\caption{Comparison with State-of-the-Art Methods on FERV39K. $^{\dagger}$: Learnable Anchors instead of the AU Prior; N/A: Not Reported. Red: Best; Green: Second; Gold: Third}
\label{tab:ferv}
\resizebox{\columnwidth}{!}{%
\begin{tabular}{lccc}
\toprule
Method & UAR (\%) & WAR (\%) & Dis./Fea. (\%) \\
\midrule
MAE-DFER \cite{r6} & 43.12 & 52.07 & \rtwo{17.99} / \rtwo{17.17} \\
FineCLIPER \cite{r34} & \rtwo{45.22} & \rtwo{53.98} & N/A \\
DFER-CLIP \cite{r58} & 41.27 & 51.65 & N/A \\
A3lign-DFER \cite{r37} & 41.87 & 51.77 & N/A \\
UMBEnet \cite{r60} & \rthree{44.01} & 52.10 & N/A \\
MICACL \cite{r64} & 40.25 & 48.57 & N/A \\
HDF \cite{r65} & 40.49 & 50.30 & N/A \\
PE-CLIP \cite{r36} & 41.57 & 51.26 & N/A \\
PTH-Net \cite{rpth} & 40.29 & 50.47 & \rthree{10.49} / \rthree{13.69} \\
Robust-DFER \cite{r67} & 36.47 & 48.60 & N/A \\
S4D \cite{r63} & 43.41 & \rthree{53.65} & N/A \\
\midrule
AU-MambaFER$^{\dagger}$ & \rone{46.39} & \rone{55.69} & \rone{20.80} / \rone{21.60} \\
\bottomrule
\end{tabular}}
\end{table}

\subsubsection{Results on MAFW}
MAFW tests the model on 11 classes, four of them beyond the seven basic classes. As shown in Table~\ref{tab:mafw}, which reports the mean over five folds and the best fold, the best fold (Fold~4) reaches 50.18\% UAR and 62.88\% WAR, and the mean over five folds is 44.32\% UAR. This mean is above the UAR of MAE-DFER, DFER-CLIP, A3lign-DFER, MMA-DFER, S4D, and PTH-Net, but below FineCLIPER and the audio-visual AVF-MAE++, CLAIP-Emo, and UMBEnet. Anxiety has the highest recall of these four classes (41.06\%). The MAFW baselines report no per-class recall.

\begin{table}[t]
\centering
\caption{Comparison with State-of-the-Art Methods on MAFW (11 Classes). $^{\ast}$: Audio-Visual Method. Red: Best; Green: Second; Gold: Third; Best-Fold Rows Are Not Ranked}
\label{tab:mafw}
\resizebox{\columnwidth}{!}{%
\begin{tabular}{lcc}
\toprule
Method & UAR (\%) & WAR (\%) \\
\midrule
MAE-DFER \cite{r6} & 41.62 & 54.31 \\
DFER-CLIP \cite{r58} & 39.89 & 52.55 \\
A3lign-DFER \cite{r37} & 42.07 & 53.24 \\
FineCLIPER \cite{r34} & 45.01 & 56.91 \\
MMA-DFER$^{\ast}$ \cite{r61} & 44.25 & \rthree{58.45} \\
S4D \cite{r63} & 43.72 & 58.44 \\
PTH-Net \cite{rpth} & 40.58 & 53.04 \\
AVF-MAE++$^{\ast}$ \cite{r68} & \rthree{46.05} & \rtwo{60.24} \\
CLAIP-Emo$^{\ast}$ \cite{r62} & \rtwo{46.65} & \rone{61.18} \\
UMBEnet$^{\ast}$ \cite{r60} & \rone{46.92} & 57.25 \\
\midrule
AU-MambaFER (K=3), mean (5-fold) & 44.32 & 54.82 \\
AU-MambaFER (K=3), best fold & 50.18 & 62.88 \\
\bottomrule
\end{tabular}}
\end{table}

\subsection{Generalization to Lab-Controlled Benchmarks}
\label{sec:lab}
\begin{figure*}[t]
\centering
\includegraphics[width=0.32\textwidth]{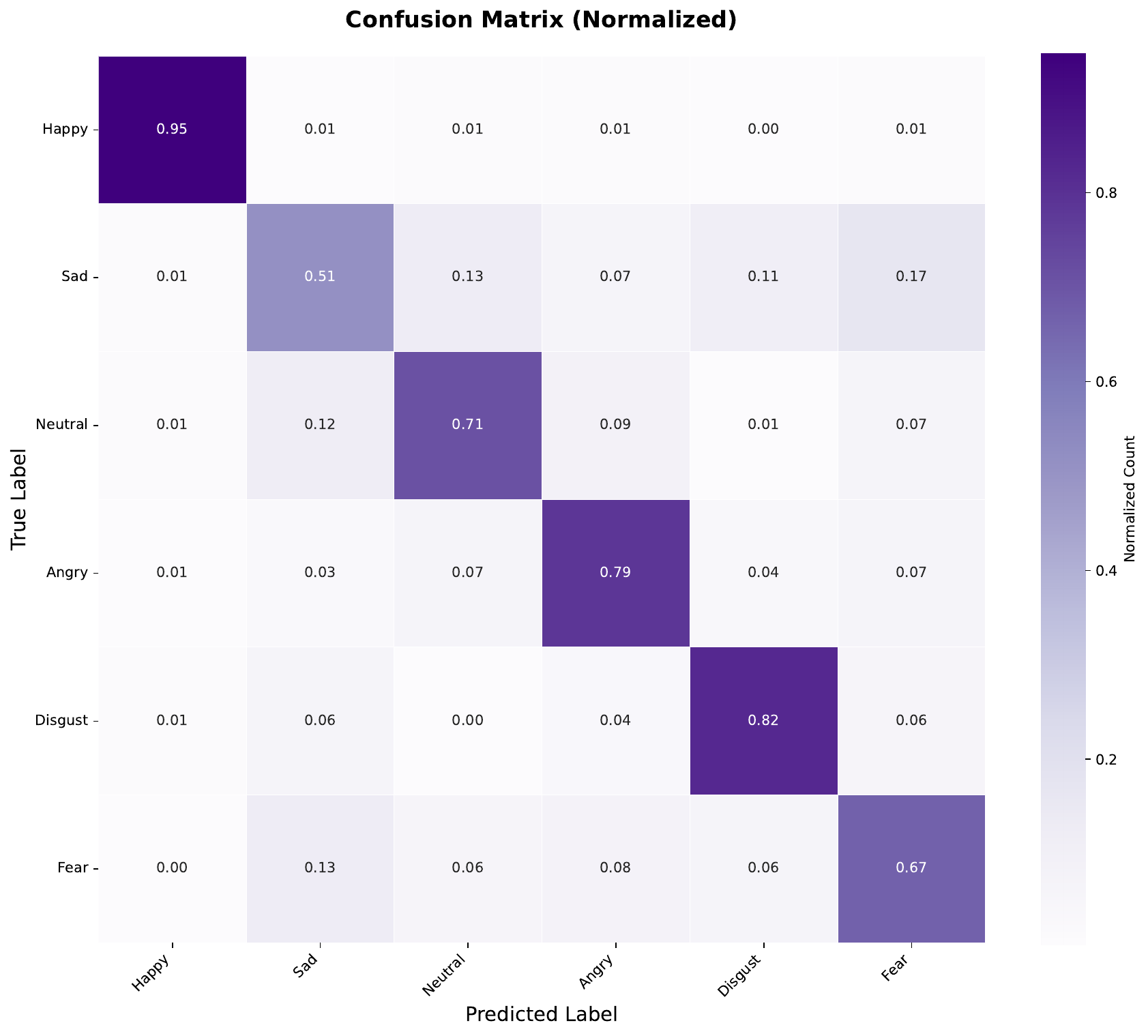}\hfill
\includegraphics[width=0.32\textwidth]{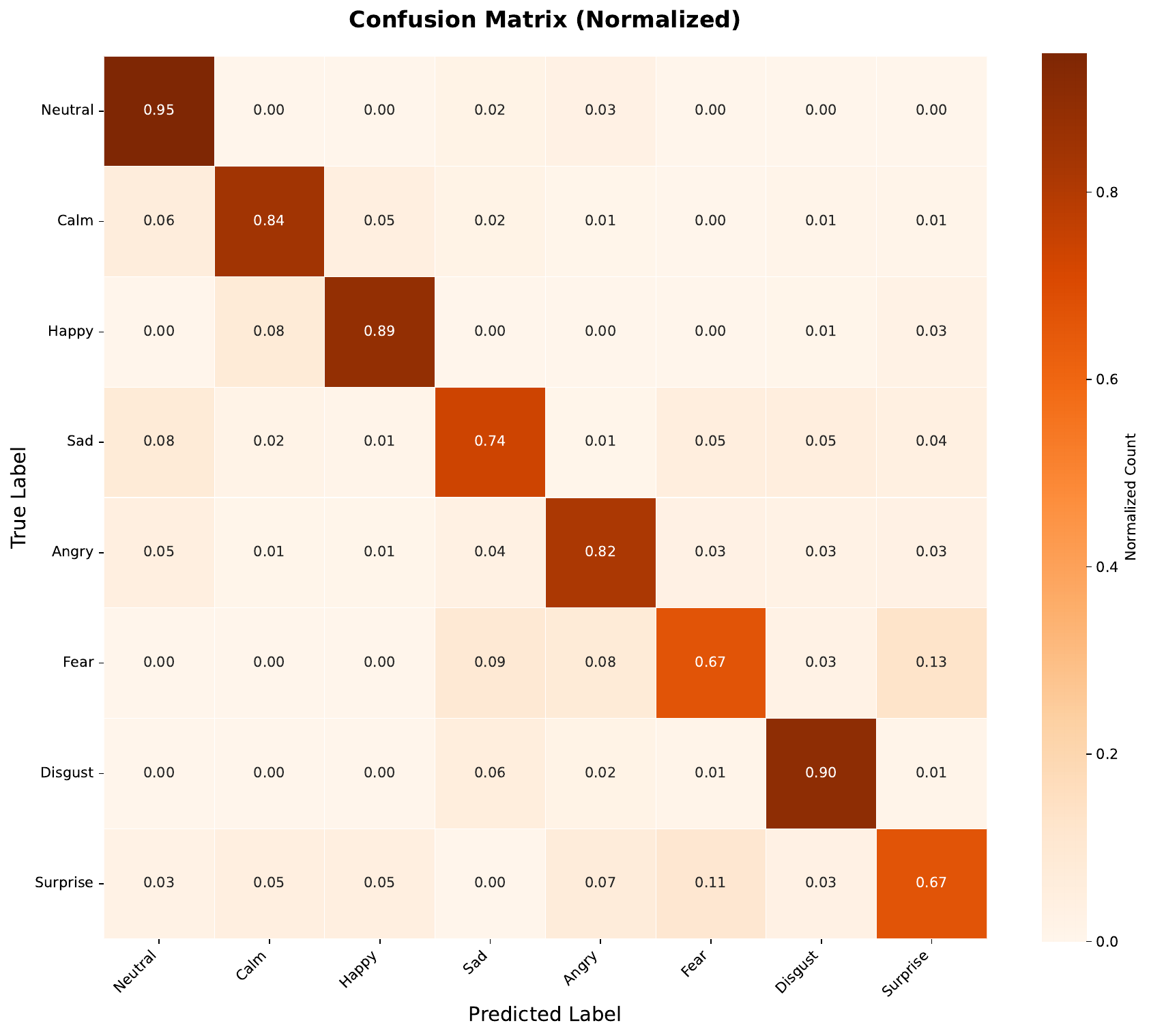}\hfill
\includegraphics[width=0.32\textwidth]{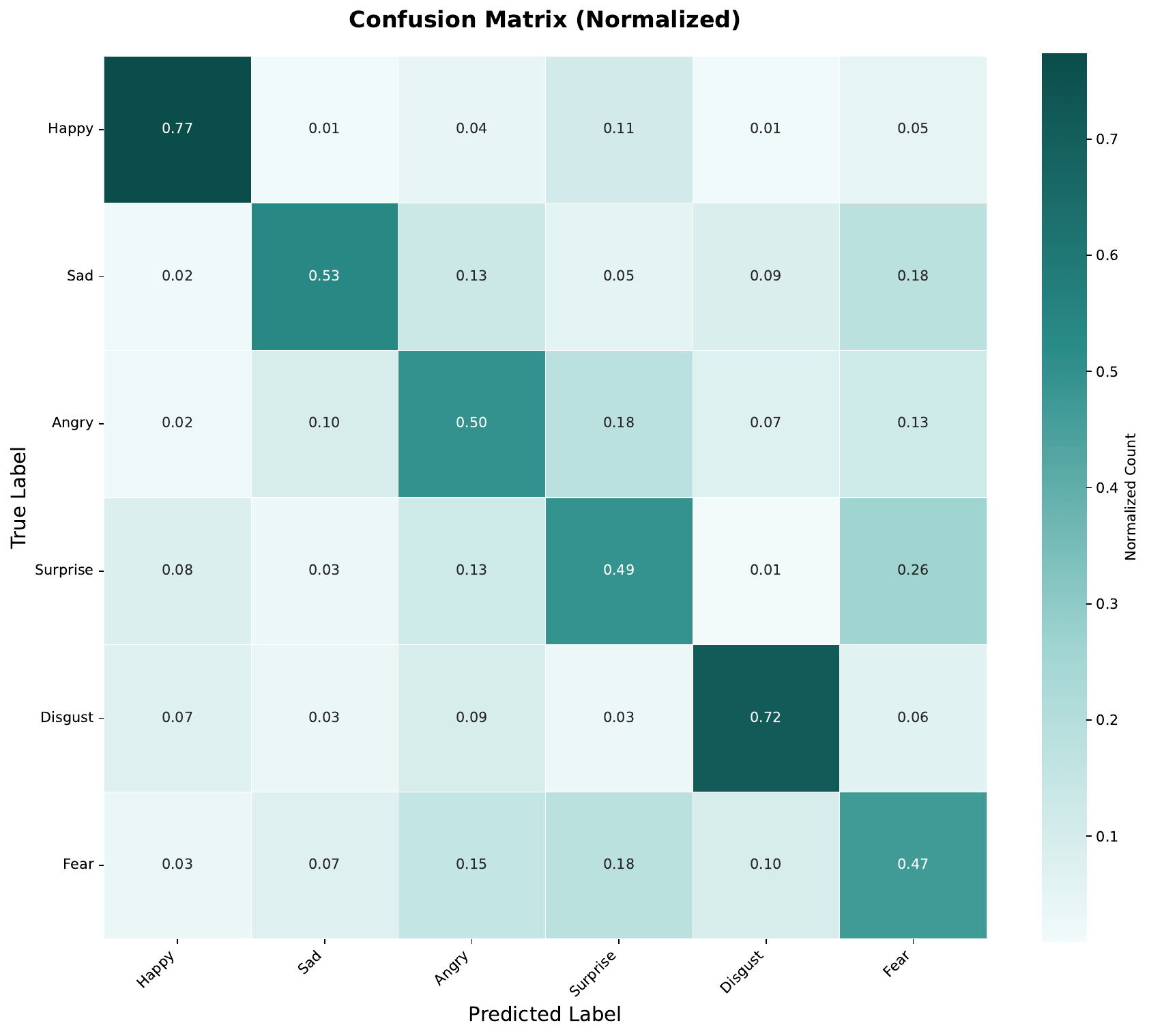}
\caption{Confusion matrices on the lab-controlled benchmarks, normalized per true class and pooled over the test folds: (left) CREMA-D, (center) RAVDESS, (right) eNTERFACE05.}
\label{fig:cmlab}
\end{figure*}

In Table~\ref{tab:lab}, we evaluate AU-MambaFER ($K=3$) on CREMA-D, RAVDESS, and eNTERFACE05 to test whether the AU-anchored design transfers to acted, lab-controlled data. The table gives the mean and standard deviation over the test folds and the Disgust and Fear recall pooled over the folds; the mean UAR is 74.10\%, 80.86\%, and 57.95\%. Fig.~\ref{fig:cmlab} shows the normalized confusion matrices pooled over the test folds, which we analyze below. These runs use the same backbone, LoRA rank, prototype bank, auxiliary losses, focal loss, and $5\times$ minority oversampling as the DFEW and MAFW runs, with batch size 4. Each fold has one checkpoint, selected on the validation subset, so UAR and WAR come from the same model.

\begin{table}[!t]
\centering
\caption{Results on Three Lab-Controlled Benchmarks}
\label{tab:lab}
\resizebox{\columnwidth}{!}{%
\begin{tabular}{lcccccc}
\toprule
Dataset & Classes & Folds & UAR (\%) & WAR (\%) & Dis.\ (\%) & Fea.\ (\%) \\
\midrule
CREMA-D & 6 & 5 & 74.10 $\pm$ 2.00 & 74.18 $\pm$ 2.00 & 82.4 & 66.7 \\
RAVDESS & 8 & 6 & 80.86 $\pm$ 6.47 & 79.93 $\pm$ 6.65 & 90.1 & 66.7 \\
eNTERFACE05 & 6 & 5 & 57.95 $\pm$ 3.40 & 57.94 $\pm$ 3.41 & 71.6 & 47.0 \\
\bottomrule
\end{tabular}}
\end{table}

\subsubsection{Minority Classes}
Disgust and Fear behave differently on acted data. Disgust is among the best-recognized classes on all three datasets (82.4\%, 90.1\%, and 71.6\%), while it is among the weakest on DFEW and FERV39K. Posed Disgust shows a strong nose wrinkle and upper-lip raise (AU9/AU10). The knowledge matrix assigns these AUs only to Disgust (Table~\ref{tab:aumatrix}), so its anchor has little anatomical competition. Fear recall is 66.7\% on CREMA-D and RAVDESS and 47.0\% on eNTERFACE05.

\subsubsection{AU-Overlap Confusions}
The largest errors again follow the AU structure of Fig.~\ref{fig:motivation}. On RAVDESS, the two largest errors are Fear$\to$Surprise (13.0\%) and Surprise$\to$Fear (10.9\%). This pair has the highest AU Jaccard similarity in Table~\ref{tab:aumatrix} (0.50; shared AU1/AU2/AU5/AU26). On eNTERFACE05, the same pair gives the largest error, Surprise$\to$Fear (26.0\%), together with Fear$\to$Surprise (17.7\%). CREMA-D has no Surprise class. Its largest error is Sad$\to$Fear (16.8\%), and these two classes share AU1 and AU4. Over all ordered class pairs with active AUs, the confusion rate correlates positively with AU Jaccard similarity (Spearman $\rho=0.70$ on CREMA-D, $0.54$ on RAVDESS, $0.46$ on eNTERFACE05).

\subsubsection{Classes Without an AU Signature}
The second error group involves classes with an all-zero AU row. On CREMA-D, Sad$\to$Neutral (12.8\%) and Neutral$\to$Sad (12.0\%) are the second and fourth largest errors. On RAVDESS, Happy is confused with Calm (8.3\%), which, like Neutral, has no AU row. Their prototypes are therefore learned from data alone.

\subsubsection{Speech-Related Mouth Movement}
On eNTERFACE05, Angry$\to$Surprise (18.1\%) is the second largest error. The subjects speak a scripted sentence while posing, so the mouth opens (AU25/AU26/AU27) in every class, which resembles the jaw drop of Surprise.

\subsection{Ablation Studies}
\label{sec:ablation}
In this subsection, we conduct ablation studies on DFEW to examine the number of prototypes per class, the Mamba blocks, and the LoRA rank.

\subsubsection{Prototype Multiplicity ($K$)}
Firstly, we vary $K\in\{1,2,3,5\}$ on DFEW to find the number of prototypes per class. As shown in Table~\ref{tab:kablation}, $K=1$ gives the highest mean UAR (68.43\%), WAR (76.43\%), and Disgust recall (36.54\%). It also gives the lowest UAR standard deviation across folds (paired tests in Supplementary Section~S7). We attribute this to DFEW's movie clips, which often start near the peak of the expression. On 536 DFEW training clips, MediaPipe blendshape intensities show that 28.7\% of the clips start at 90\% or more of their peak intensity, against 7.0--20.7\% on the three lab datasets (Supplementary Section~S6). Such clips do not fit the onset-mid-apex split when $K>1$. $K=5$ gives the highest Fear recall (53.88\%), which suggests that Fear varies more within its class. Supplementary Fig.~S2 plots the $K$ sweep: UAR and WAR change little across $K$, while Disgust and Fear recall vary more.

\begin{table}[t]
\centering
\caption{Ablation of Prototype Multiplicity $K$ on DFEW (5-Fold Mean). $^{\ast}$: Default. Red: Best; Green: Second; Gold: Third}
\label{tab:kablation}
\begin{tabular}{ccccc}
\toprule
$K$ & Disgust (\%) & Fear (\%) & UAR (\%) & WAR (\%) \\
\midrule
1$^{\ast}$ & \rone{36.54} & \rthree{51.66} & \rone{68.43} & \rone{76.43} \\
2 & \rtwo{31.74} & 50.34 & 67.36 & \rthree{76.09} \\
3 & \rthree{31.02} & \rtwo{51.88} & \rthree{67.40} & 76.00 \\
5 & 29.66 & \rone{53.88} & \rtwo{67.44} & \rtwo{76.11} \\
\bottomrule
\end{tabular}
\end{table}

\subsubsection{Mamba Ablation}
Subsequently, we isolate the temporal model by retraining the $K=1$ recipe on DFEW Fold~1 with and without the Mamba blocks, using three seeds. Without Mamba, the frame features go directly to the linear head and the AU anchor head. All other settings are the same, and both versions stop after 12 epochs. These runs are retrained for the ablation, so their values differ slightly from the Fold~1 entry of the main tables. Each entry of Table~\ref{tab:mamba} is taken at the epoch with the highest UAR. As shown there, Mamba raises WAR in all three seeds, by 1.47 points on average (from 75.85\% to 77.32\%), at a similar UAR. Even the best WAR over all 12 epochs without Mamba (76.51\%) stays below the lowest WAR with Mamba (76.80\%). Mamba therefore raises overall accuracy but not UAR; as a single-fold result, we read it as limited evidence.

\begin{table}[t]
\centering
\caption{Mamba Ablation on DFEW Fold~1 ($K=1$, Three Seeds)}
\label{tab:mamba}
\setlength{\tabcolsep}{4.5pt}
\begin{tabular}{ccccc}
\toprule
 & \multicolumn{2}{c}{With Mamba} & \multicolumn{2}{c}{Without Mamba} \\
Seed & UAR (\%) & WAR (\%) & UAR (\%) & WAR (\%) \\
\midrule
42 & 67.07 & 76.80 & 67.73 & 75.91 \\
43 & 68.28 & 77.66 & 68.14 & 76.29 \\
44 & 65.90 & 77.49 & 66.85 & 75.35 \\
\midrule
Mean & 67.08 & \rone{77.32} & \rone{67.57} & 75.85 \\
\midrule
Original run, 42 & 69.34 & 78.00 & -- & -- \\
\bottomrule
\end{tabular}
\end{table}

\subsubsection{LoRA Rank Sensitivity}
Lastly, we compare LoRA ranks to check how much the adaptation capacity of the backbone matters. Only one pair of runs differs in the rank alone: DFEW Fold~4 with $K=3$ and cross-entropy loss, where every other setting, including $\alpha=32$ and the learning-rate schedule, is the same. As shown in Table~\ref{tab:lora}, $r=16$ gives 65.88\% UAR and 74.22\% WAR, against 64.68\% and 73.54\% for $r=8$. Disgust recall rises from 31.0\% to 34.5\%, and Fear recall does not change. This is a single fold and a single seed, so we read it as a trend, not as proof. Training the backbone fully without LoRA did not complete: with all 312M parameters of the backbone and heads trainable, the model did not fit in GPU memory. We therefore use $r=16$ by default.

\begin{table}[t]
\centering
\caption{LoRA Rank Ablation on DFEW Fold~4. $^{\ast}$: Default}
\label{tab:lora}
\begin{tabular}{ccccc}
\toprule
Rank & UAR (\%) & WAR (\%) & Dis. (\%) & Fea. (\%) \\
\midrule
No LoRA & \multicolumn{4}{c}{runs did not complete (GPU memory)} \\
$r=8$ & 64.68 & 73.54 & 31.0 & \rone{45.6} \\
$r=16^{\ast}$ & \rone{65.88} & \rone{74.22} & \rone{34.5} & \rone{45.6} \\
\bottomrule
\end{tabular}
\end{table}

\subsection{Visualization}

We further examine AU-MambaFER through visualization studies, including confusion matrices, Grad-CAM attention, and t-SNE.

\subsubsection{Confusion Matrices}
\begin{figure*}[t]
\centering
\includegraphics[width=0.30\textwidth]{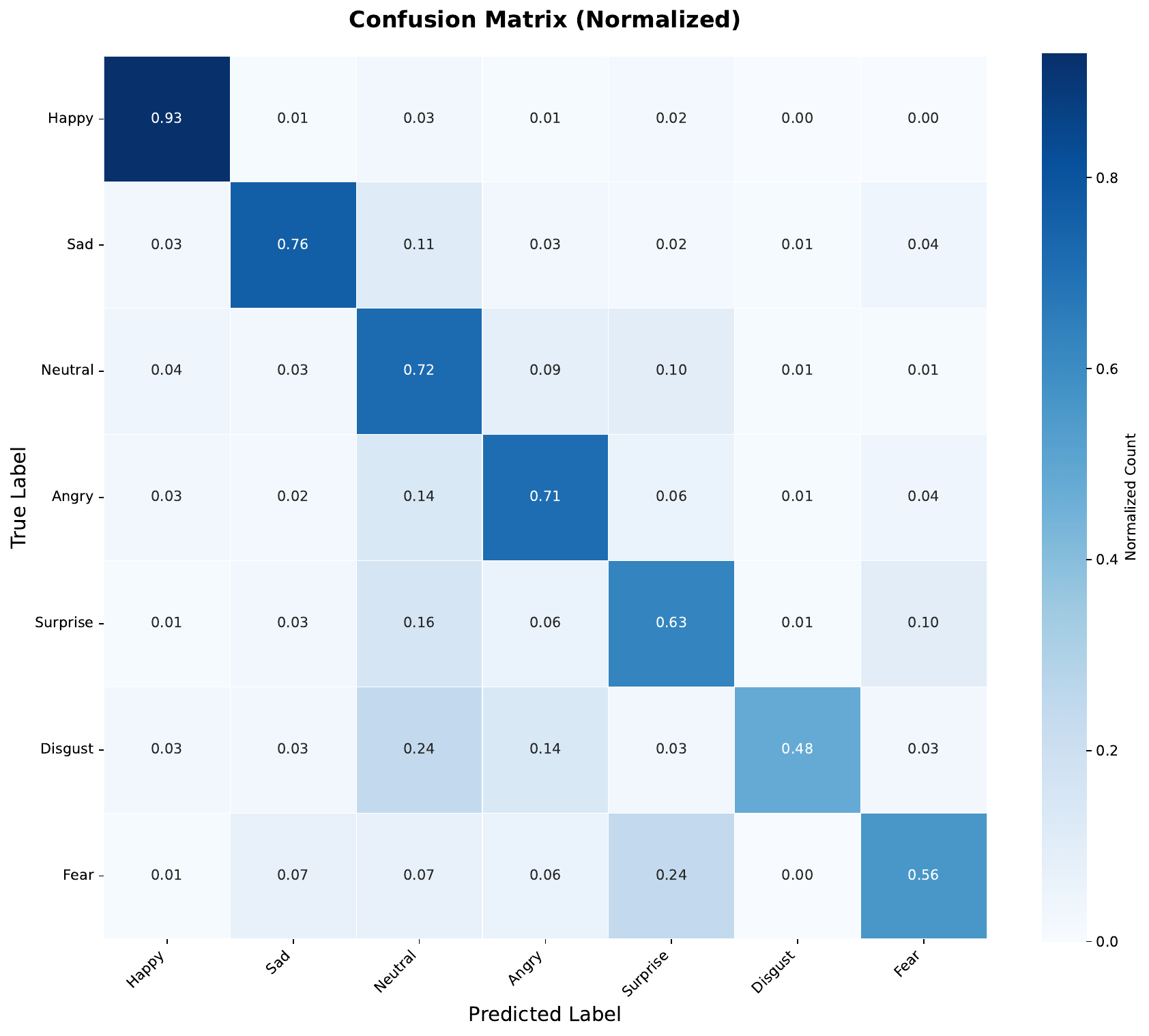}\hfill
\includegraphics[width=0.30\textwidth]{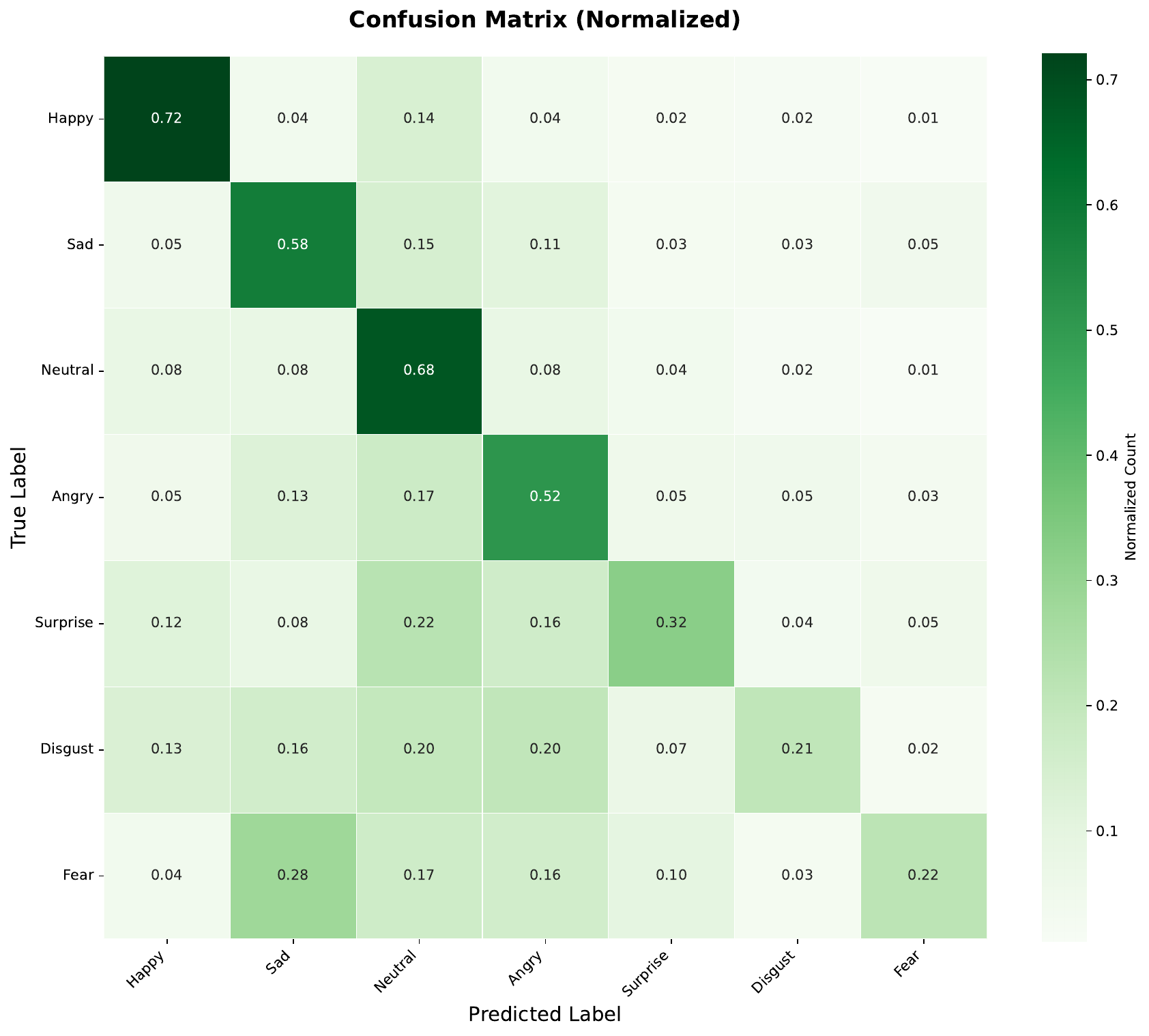}\hfill
\includegraphics[width=0.30\textwidth]{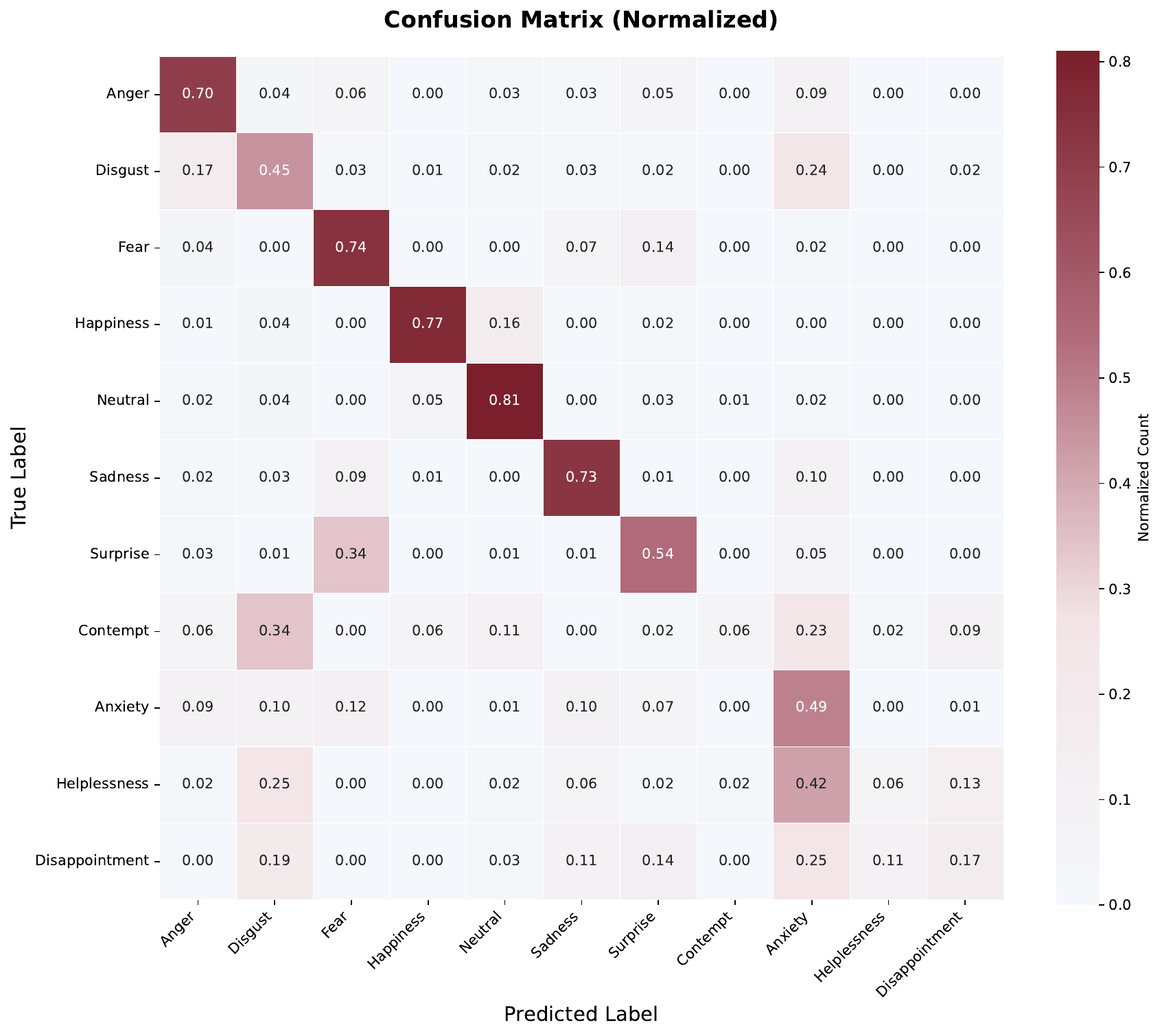}
\caption{Confusion matrices on (left) DFEW, (center) FERV39K, and (right) MAFW.}
\label{fig:cm}
\end{figure*}

We visualize the normalized confusion matrices of DFEW Fold~2 ($K=5$), FERV39K (learnable anchors), and MAFW Fold~4 ($K=3$); Supplementary Section~S8 shows every fold. As seen in Fig.~\ref{fig:cm}, Disgust and Fear remain the hardest classes on FERV39K (recall 0.21 and 0.22), because they make up only 5.9\% and 5.4\% of the FERV39K training data (Table~\ref{tab:fervimbalance}). On DFEW, Disgust is most often confused with Neutral (0.24) and Angry (0.14), and on MAFW Contempt and Helplessness are the weakest classes (0.06 each). These are among the rarest MAFW classes, at 2.6\% and 2.9\% of the clips. In contrast, Happy reaches the highest recall on DFEW (0.93), consistent with its distinct AU6+AU12 signature. This suggests that the remaining errors concentrate on rare classes and on classes with shared or absent AU structure.

\subsubsection{Grad-CAM Attention}
\begin{figure}[t]
\centering
\includegraphics[width=\columnwidth]{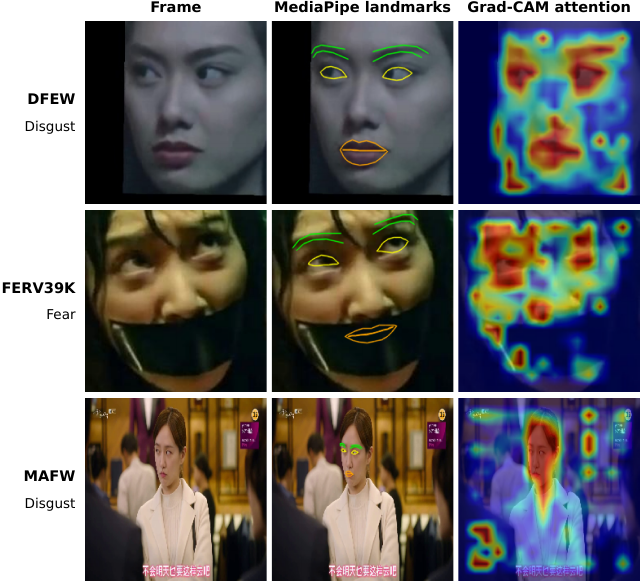}
\caption{Grad-CAM heatmaps with MediaPipe AU landmark overlays: (top) DFEW, (middle) FERV39K, (bottom) MAFW.}
\label{fig:heatmap}
\end{figure}

We overlay Grad-CAM heatmaps and MediaPipe AU landmarks on one validation clip per dataset to check whether the attention falls on the AU regions that the knowledge matrix predicts. As seen in Fig.~\ref{fig:heatmap}, on DFEW the Disgust sample shows activation on the brow and the nasolabial fold. These are the AU4 and AU9/AU10 regions of Disgust (Table~\ref{tab:aumatrix}), even though Disgust is the rarest class in training. On FERV39K, the lower face of the Fear sample is occluded. Attention falls on the visible brow and eye region (AU1/AU2/AU5) and not on the hidden mouth. On MAFW, the Disgust sample shows activation in the face that fits the predicted AUs. A second hotspot lies over the burned-in subtitle text, which MAFW hard-codes into its clips.

\subsubsection{t-SNE Visualization}
We map the input features of the linear head with t-SNE (Supplementary Fig.~S1; DFEW fold-1 and MAFW fold-4 test clips; FERV39K validation clips of the AU-prior model of Supplementary Section~S3). The classes form the clearest clusters on DFEW. On every dataset, classes that share more AUs lie closer together: the similarity of class centroids follows the AU Jaccard similarity of Table~\ref{tab:aumatrix} (Spearman $\rho = 0.61$, 0.60, and 0.71).

\subsection{Computational Cost}
\label{sec:compute}
The ViT-L/14 CLIP backbone accounts for more than 99\% of the 2.64 TFLOPs per 16-frame clip. On one RTX 5090, inference takes 26~ms per clip and 1.4~GB of GPU memory, and one training step (batch 8, gradient checkpointing) peaks at 6.0~GB. LoRA adds 6.3M trainable parameters (2.1\% of the backbone). It does not reduce inference cost, because the frozen weights are still evaluated in full. ViT-B/16 CLIP needs 22\% of these FLOPs (7.7~ms per clip), and in the one matched run we have (DFEW Fold~4, $K=3$, cross-entropy loss), ViT-B/16 reaches 61.45\% UAR against 65.88\% for ViT-L/14. The Mamba blocks and both heads account for less than 0.01\% of the FLOPs.

\section{Conclusion}
\label{sec:conclusion}
In this work, we presented AU-MambaFER for in-the-wild DFER. It grounds prototype-based metric learning in FACS anatomy, models temporal dynamics with stacked Mamba blocks, and reduces class imbalance at the data, feature, and decision-boundary levels. AU-MambaFER reaches the highest UAR among the compared visual-only methods on DFEW, and a variant with learnable anchors instead of the AU prior reaches the highest UAR among the compared methods on FERV39K. The $K$ ablation shows that a single prototype per class is the best and most stable setting on DFEW, and the single-fold Mamba ablation shows that Mamba raises WAR, not UAR.

AU-MambaFER has two limitations. First, the ViT-L/14 backbone accounts for almost all of the inference cost (Section~\ref{sec:compute}), so we will distill the AU-anchored head onto ViT-B/16, which needs 22\% of the FLOPs, for deployment on small devices. Second, the equal onset, mid, and apex chunks of the phase-aware EMA update do not fit clips whose apex comes early, so we will place the phase boundaries at AU intensity peaks estimated from facial landmarks. In future work, we will also give the four non-basic MAFW classes a richer AU vocabulary (e.g., AU14 for Contempt) and add audio as a second input stream. \textit{Responsible use.} We did not measure performance across demographic groups, and the model predicts expression categories, not inner emotional states. The EU AI Act \cite{raiact} prohibits facial emotion recognition in workplaces and education institutions, except for medical or safety reasons, and treats other uses as high risk.

\section*{Acknowledgment}
The authors thank the members of the Computational Intelligence and Computer-Interaction Laboratory for helpful discussion.

\begin{IEEEbiography}[{\includegraphics[width=1in,height=1.25in,clip,keepaspectratio]{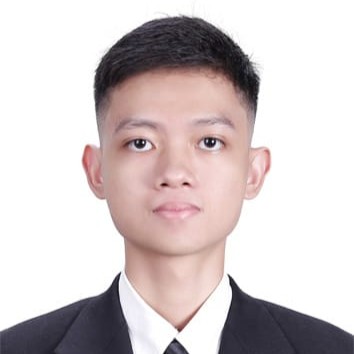}}]{Theophilus Ezra Nugroho Pandin}
received his Bachelor of Engineering degree from the Department of Electrical Engineering at Widya Mandala Surabaya Catholic University, Indonesia, in 2024, after completing his undergraduate studies from 2020 to 2024. He is currently pursuing his Master's degree at the Department of Electrical Engineering, National Taiwan University of Science and Technology (NTUST), Republic of China (Taiwan). As a Research Assistant in the Computational Intelligence and Human-Computer Interaction Laboratory at NTUST, his research interests center on advanced deep learning architectures, specifically investigating the application of Mamba-SSM (State Space Models) for facial expression recognition tasks.
\end{IEEEbiography}

\begin{IEEEbiography}[{\includegraphics[width=1in,height=1.25in,clip,keepaspectratio]{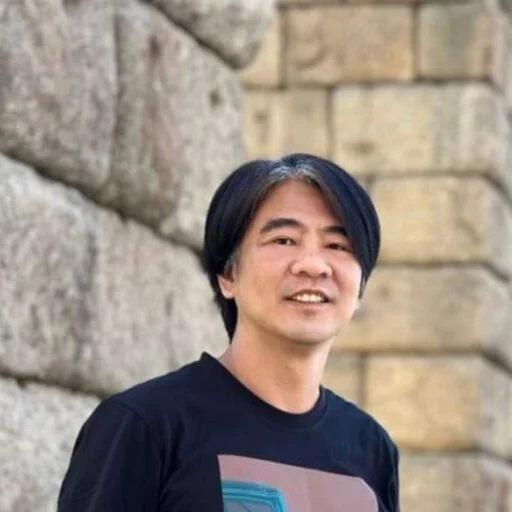}}]{Yi-Zeng Hsieh}
(Senior Member, IEEE) received the B.S., M.S., and Ph.D. degrees in computer science and information engineering from National Central University, Taoyuan City, Taiwan, in 2004, 2006, and 2012, respectively. He is currently a Professor with the Department of Electrical Engineering, National Taiwan University of Science and Technology, Taipei, Taiwan. He has authored or coauthored more than 100 journal and refereed conference papers. His research interests include deep learning, machine learning, neural networks, pattern recognition, image processing, computer vision, and swarm intelligence. He is also a Senior Member of both the IEEE Consumer Technology Society and the IEEE Signal Processing Society. He was a Member of both IET Taipei Local Network and IET Japan Local Network. He was an Associate Editor for multiple IEEE Transactions. In 2023, he was recognized as an Outstanding Young Scholar by the IEEE Consumer Technology Society.
\end{IEEEbiography}

\end{document}